\documentclass[10pt]{article}

\usepackage[left=0.85in,right=0.85in,top=0.8in,bottom=0.8in]{geometry}
\usepackage[T1]{fontenc}
\usepackage[utf8]{inputenc}
\usepackage{times}

\usepackage{microtype}
\usepackage{amsmath,amssymb,amsfonts}
\usepackage{booktabs}
\usepackage{graphicx}
\usepackage{xcolor}
\usepackage{hyperref}
\usepackage[round,authoryear]{natbib}
\usepackage{caption}

\definecolor{pkblue}{HTML}{1E5AA8}
\hypersetup{
  colorlinks=true,
  linkcolor=pkblue,
  citecolor=pkblue,
  urlcolor=pkblue
}
\title{\vspace{-2.0em}\textbf{\Large Borrowing Another Model's Eyes: Zero-Shot Cross-Modal Transfer to Text-Only LLMs}}

\author{\vspace{-0.4em}
  \textbf{Adrian Catalan} \\[2pt]
  Universidad Galileo \\
  \texttt{adriancatalan@galileo.edu}
}
\date{}

\begin{document}
\maketitle
\vspace{-1.4em}

\begin{abstract}
Even when two language models are trained separately, their internal states can still line up. This can be achieved by using a simple linear map: letting one model use another model's hidden states to recall facts without any training (Plato's Key). Until now, this has only been tested on English text. In this work, we ask a simpler question: can a text-only LLM answer a question about an image it never saw, using hidden states from a vision-language model (VLM) of another family? Using one rotation and one scale factor fit only on 825 text facts, we pair two open VLMs with three frozen text-only models. When testing, the VLM sees a photo of a country flag or a landmark with no name in the prompt, and we drop its rotated visual vector into the blind LLM. Selecting the donor layer on 59 validation images, this text-only zero-shot map reaches 39.0\% Top-1 accuracy out of 50 choices on 59 unseen test images in \texttt{Gemma-2-9B-it}, plus an exploratory peak of 30.5\% in \texttt{Llama-3.1-8B-Instruct}, while shuffled, gray, and random-rotation controls stay under 7\%. In a separate visually calibrated experiment that subtracts one constant vision-to-text shift estimated on 59 validation images, accuracy rises to 42.4\% Top-1 and 15.3\% first-token exact match in \texttt{Gemma-2-9B-it}, and \texttt{Gemma-4-E4B-it} also transfers above controls.
\end{abstract}

\section{Introduction}
\label{sec:intro}

Models trained on images and models trained on text often organize nearby concepts in similar ways, an idea known as the Platonic Representation Hypothesis \citep{huh2024platonic}. Measuring similarity with scores like CKA does not tell us if a visual vector from one model can actually make a separate text-only model recall a fact. \citet{cheng2026platoskey} tested this kind of transfer on English text with \emph{Plato's Key}: one rotation and one scale factor let a frozen LLM read factual keys from another LLM. However, they did not test whether the same map works when the input is an image.

Other multimodal papers look at nearby parts of this problem; however, they do not focus on cross-family transfer without training. \citet{liang2022modality} showed the modality gap: that image and text vectors sit in shifted parts of latent space in contrastive models. They do not test if fixing that shift lets a separate text-only LLM read visual states. Recent VLM patching papers track how visual features move from image patches to text tokens, but always inside one model with the same weights \citep{neo2025towards,kaduri2025whats,basu2024information,salazar2026pathways}. \citet{schwettmann2023multimodal} found multimodal neurons in a text-only model only after training a visual adapter, and LiMBeR \citep{merullo2023limber} mapped image features into a frozen LM using a supervised linear projection. Concurrent community work in December 2026 explores related directions: Constellation \citep{zaffino2026constellation} maps video and audio encoders into \texttt{Qwen3-8B} with a supervised ridge regression on 1,200 paired captions, \citet{travis2026dinov2} rotates DINOv2 into \texttt{Qwen3-4B} (7.9\% Top-1, 22.1\% Top-10), and \citet{avni2026outlier} finds that zeroing roughly ten massive activation outlier coordinates can recover failed Procrustes alignments across LLMs. None of these studies takes our approach: calibrate an orthogonal rotation strictly on text inside a VLM, and verify whether it drives knowledge retrieval in blind text-only LLMs from different families.

\begin{figure}[t]
  \centering
  \includegraphics[width=0.92\textwidth]{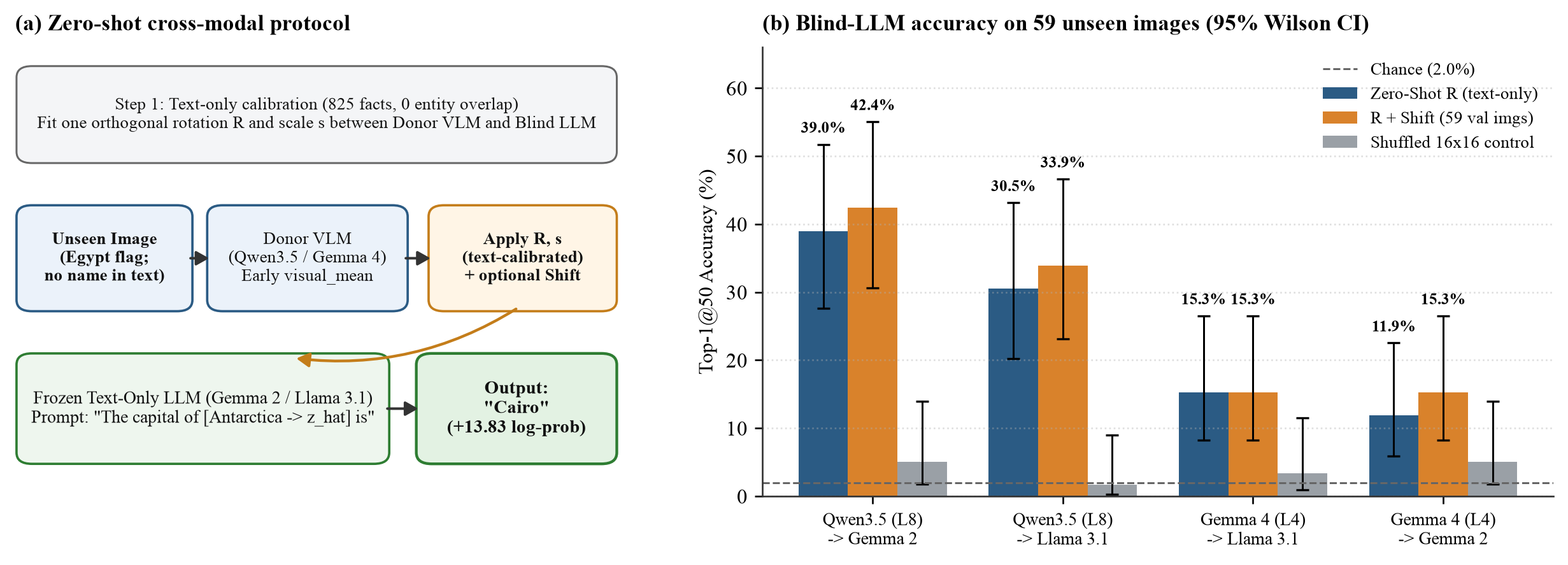}
  \caption{Cross-modal Plato's Key protocol and main blind-LLM results. \textbf{(a)} One orthogonal rotation $R$ and scale $s$ are fit on 825 text-only facts, then applied to early-layer visual patch averages from a donor VLM and injected into a frozen text-only LLM. \textbf{(b)} Top-1@50 accuracy on 59 unseen images (95\% Wilson CIs) comparing strictly zero-shot text-calibrated transfer, visually calibrated centroid shift (59 validation images), and $16\times16$ patch-shuffled controls.}
  \label{fig:overview}
\end{figure}

We test this using subject-token factual recall \citep{meng2022locating,geva2023dissecting} and zero-shot latent alignment \citep{moschella2023relative}. We pair two open VLMs with three frozen text-only models, as shown in Figure~\ref{fig:overview}. Using a rotation fit only on text, blind LLMs answer factual questions about unseen photos well above shuffled, gray, and random-rotation controls, reaching 39.0\% Top-1 accuracy out of 50 choices. Looking across donor layers, that signal lives in the average of early image patches, whereas the last token of the neutral prompt stays near chance at every layer.

\section{Method}
\label{sec:method}

Let us consider an example from our test set. Take a donor VLM $A$ (\texttt{Qwen3.5-9B}) and a frozen text-only recipient $B$ (\texttt{Gemma-2-9B-it}) that has never processed an image. We first feed both models 825 plain English text facts covering 328 entities across seven categories, such as elements, US states, books, and companies, with zero overlap with our test countries or landmarks. We record hidden vectors from donor layer $\ell_A$ and recipient layer $\ell_B$ at the last token of each subject, then we compute one orthogonal rotation $R$ and one global scale factor $s$:
\begin{equation}
  \hat{z}_B = \mu_B + s R (z_A - \mu_A).
  \label{eq:procrustes}
\end{equation}
We compute $R$ in one step with orthogonal Procrustes \citep{schonemann1966procrustes}, a standard matrix method that lines up two vector spaces with a pure rotation and no stretching. Because \texttt{Gemma-2-9B-it} has large activation spikes, we use the more stable SVD solver (\texttt{gesvd}) when fitting it. The number $s$ simply rescales the vectors so both models have the same overall size. At test time, we show $A$ a photo of the Egyptian flag with the neutral prompt ``This is a photo of'' and no country name in the text. We average $A$'s image patch vectors at layer 8, apply Equation~(\ref{eq:procrustes}), and paste $\hat{z}_B$ into $B$ at layer 15 over a neutral placeholder with no real capital (``Antarctica'') in ``The capital of Antarctica is''. With all weights of $B$ frozen, $B$ predicts ``Cairo'' as its top next token ($+13.83$ log-probability gain).

We compare two ways of aligning the models. In the zero-shot setup, $R$ and $s$ come strictly from text facts, with zero images used during fitting. In the visually calibrated setup ($R + \text{Shift}$), we use 59 validation images to find the average difference between image and text vectors inside donor $A$. Following \citet{liang2022modality}, we then subtract that single shift before running Equation~(\ref{eq:procrustes}). In order to compare, we also fit a direct image-to-text rotation ($R_{\text{img2text}}$) and a standard linear Ridge regression on those same 59 validation images, keeping in mind that 59 image pairs provide far less fitting data than 825 text facts.

To pick the recipient layer $\ell_B$, we look only at text validation pairs and choose the layer with the highest cosine similarity (layer 15 in \texttt{Gemma-2-9B-it}, layer 13 in \texttt{Llama-3.1-8B-Instruct}). Doing the same for the donor layer $\ell_A$ picks late layers (L10 to L18) where visual transfer is weak. Because of that, we sweep six donor depths (9\% to 56\%). On our 59 validation images (\texttt{val\_vis}), this sweep selects L8 for \texttt{Qwen3.5-9B} into \texttt{Gemma-2-9B-it} and L4 for \texttt{Gemma-4-E4B-it} into \texttt{Llama-3.1-8B-Instruct}, making those test evaluations confirmatory; for \texttt{Qwen3.5-9B} into \texttt{Llama-3.1-8B-Instruct} we report the exploratory test sweep.

An image turns into many patch tokens instead of one subject word, so we grab three vectors in the same forward pass: the average of all image patches (\texttt{visual\_mean}), the last image patch (\texttt{visual\_last}), and the last token of the neutral prompt (\texttt{prompt\_last}). We pair every visual swap with three controls at the same layers. One control cuts each image into a $16\times16$ grid and shuffles the squares, keeping the exact colors while breaking the object shape. Another feeds a plain gray image, and the third replaces $R$ with a random orthogonal rotation $Q$ of the same scale $s$.

We test two ungated VLM donors, \texttt{Qwen3.5-9B} and \texttt{Gemma-4-E4B-it} \citep{gemmateam2026gemma4}, against three frozen text-only recipients: \texttt{Gemma-2-9B-it}, \texttt{Llama-3.1-8B-Instruct}, and \texttt{Qwen3-8B}. Our dataset has 118 verified images split evenly into 59 validation and 59 held-out test items across 68 national flags (querying capital) and 50 Wikimedia landmarks (querying country). Automated checks confirm that every image opens cleanly, that $R$ is a true rotation, and that no entity appears in both the calibration text and the visual sets. For each test image, we rank 50 plausible answers of the same type (Top-1@50, 2\% random chance) and also check if the model writes the right first token (first-token exact match). We report 95\% Wilson confidence intervals and exact paired McNemar tests.

\section{Results}
\label{sec:results}

Table~\ref{tab:main} lists the main results at the best early donor layer, L8 for \texttt{Qwen3.5-9B} and L4 for \texttt{Gemma-4-E4B-it}. Even with zero images used to fit the rotation, \texttt{Qwen3.5-9B} transfers unseen photos into both blind text models. \texttt{Gemma-2-9B-it} reaches 39.0\% Top-1@50 and \texttt{Llama-3.1-8B-Instruct} reaches 30.5\%. Both scores sit well above random rotations: $23\times$ and $9\times$ Haar, with mean gold log-probability gains of $+5.71$ and $+3.59$ versus $+1.45$ for Haar. Every negative control stays near chance with zero exact matches. That includes shuffled $16\times16$ images, plain gray images, and random rotations. At this reported layer, without adjusting for the exploratory sweep, paired McNemar tests against shuffled images give $p = 1.9 \times 10^{-6}$ (20 wins, 0 losses) for \texttt{Gemma-2-9B-it} and $p = 1.5 \times 10^{-5}$ (17 wins, 0 losses) for \texttt{Llama-3.1-8B-Instruct}.

\begin{table}[t]
  \centering
  \footnotesize
  \setlength{\tabcolsep}{4.5pt}
  \caption{Cross-modal transfer to frozen text-only LLMs ($N = 59$ unseen images, 50 candidates, 2.0\% chance). Zero-Shot $R$ uses text calibration only; $R + \text{Shift}$ adds one modality centroid offset estimated on 59 validation images. Exact paired McNemar $p$-values compare Zero-Shot $R$ against $16\times16$ shuffled controls at the reported layer, unadjusted for donor-layer selection ($^{*}p < 0.05$, $^{***}p < 10^{-4}$; ns = not significant).}
  \label{tab:main}
  \resizebox{\textwidth}{!}{%
  \begin{tabular}{lccccc}
    \toprule
    \textbf{Donor (Layer) $\to$ Recipient} & \textbf{Text-to-Text} & \textbf{Zero-Shot $R$ [95\% CI]} & \textbf{$R + \text{Shift}$ [95\% CI]} & \textbf{1st-Tok EM (+Shift)} & \textbf{Shuffled $16\times16$} \\
    \midrule
    \texttt{Qwen3.5-9B} (L8) $\to$ \texttt{Gemma-2-9B} & 72.9\% & 39.0\%$^{***}$ [27.6, 51.7] & 42.4\% [30.6, 55.1] & 15.3\% & 5.1\% \\
    \texttt{Qwen3.5-9B} (L8) $\to$ \texttt{Llama-3.1-8B} & 62.7\% & 30.5\%$^{***}$ [20.3, 43.1] & 33.9\% [23.1, 46.6] & 8.5\% & 1.7\% \\
    \texttt{Gemma-4-E4B} (L4) $\to$ \texttt{Llama-3.1-8B} & 32.2\% & 15.3\%$^{*}$ [8.2, 26.5] & 15.3\% [8.2, 26.5] & 0.0\% & 3.4\% \\
    \texttt{Gemma-4-E4B} (L4) $\to$ \texttt{Gemma-2-9B} & 37.3\% & 11.9\% (ns) [5.9, 22.5] & 15.3\% [8.2, 26.5] & 1.7\% & 5.1\% \\
    \bottomrule
  \end{tabular}%
  }
\end{table}

\texttt{Gemma-4-E4B-it} starts from a weaker baseline. It recognizes only 60.2\% of our images on its own, compared with 95.8\% for \texttt{Qwen3.5-9B}. Even so, the same transfer pattern holds. Zero-shot transfer into \texttt{Llama-3.1-8B-Instruct} at L4 (selected on \texttt{val\_vis}) beats shuffled images with 7 wins and 0 losses ($p = 0.0156$, $+2.81$ log-probability vs.\ $+1.46$ for Haar), and adding the centroid shift lifts \texttt{Gemma-2-9B-it} above shuffled controls too (6 wins, 0 losses, $p = 0.0313$). Splitting \texttt{Gemma-4-E4B-it}'s test items by native recognition gives a simple sanity check. On the 34 images it knows, transfer into \texttt{Llama-3.1-8B-Instruct} hits 26.5\% (9/34). On the 25 images it misses, transfer is 0.0\%.

Adding the modality shift at layer 8 moves Top-1 by only two extra images ($+3.4$ points). That small gain is not significant against Zero-Shot $R$ (7 wins vs.\ 5 losses, $p = 0.77$). Still, first-token exact match in \texttt{Gemma-2-9B-it} triples from 5.1\% to 15.3\%. Looking at the raw outputs makes this concrete. Starting with a rotated photo vector, \texttt{Gemma-2-9B-it} writes ``Cairo'' for the Egyptian flag, ``Seoul'' for South Korea's flag, ``France'' for the Louvre, ``Australia'' for the Sydney Opera House, and ``Japan'' for Mount Fuji. \texttt{Llama-3.1-8B-Instruct} writes ``Seoul'', ``Ottawa'', and ``Canberra''. Both visual types work: \texttt{Gemma-2-9B-it} reaches 48.0\% on landmarks and 38.2\% on flags.

Fitting a rotation directly on the 59 validation images ($R_{\text{img2text}}$) gets 16.9\% in \texttt{Gemma-2-9B-it} and 10.2\% in \texttt{Llama-3.1-8B-Instruct}. Allowing a general linear map (Ridge regression) on those same 59 images ties orthogonal $R_{\text{img2text}}$ at 16.9\% in \texttt{Gemma-2-9B-it}. Following \citet{avni2026outlier}, we also tested zeroing out the 5, 10, or 20 largest outlier dimensions in \texttt{Gemma-4-E4B-it} and \texttt{Gemma-2-9B-it} before fitting the rotation. Even when both models have large activation spikes, turning them off made no meaningful change at layer 4 and did not rescue \texttt{Gemma-4-E4B-it} at layer 10 (text transfer stayed at 3.4\% to 5.1\%, the same as masking 10 random dimensions).

\begin{figure}[t]
  \centering
  \includegraphics[width=0.92\textwidth]{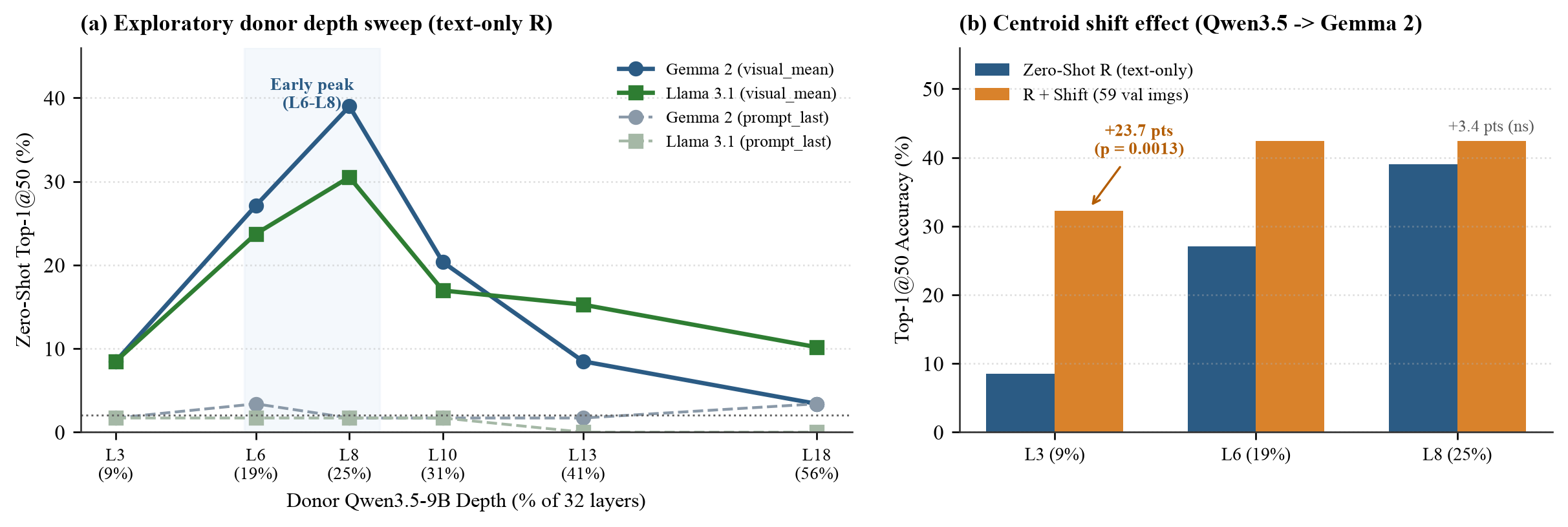}
  \caption{Exploratory donor depth sweep and early-layer centroid shift. \textbf{(a)} Zero-shot Top-1@50 accuracy of \texttt{visual\_mean} vs.\ \texttt{prompt\_last} across layers L3 to L18 of \texttt{Qwen3.5-9B} into \texttt{Gemma-2-9B-it} and \texttt{Llama-3.1-8B-Instruct}. \textbf{(b)} Effect of subtracting the validation centroid offset at early layers (L3, L6, L8) in \texttt{Gemma-2-9B-it}: the shift yields a large paired gain at L3 ($+23.7$ points, $p = 0.0013$) while L8 is already aligned by text-only $R$ ($+3.4$ points, ns).}
  \label{fig:depth}
\end{figure}

Figure~\ref{fig:depth} tracks transfer across donor depth. Picking the donor layer by text cosine alone lands late in the network (L13 for \texttt{Gemma-2-9B-it}, L18 for \texttt{Llama-3.1-8B-Instruct}), where zero-shot visual transfer drops to 8.5\% and 10.2\%. Earlier layers work much better. Early layers L6 and L8 work best under zero-shot \texttt{visual\_mean}. Right after the vision projector at layer 3, zero-shot transfer starts low at 8.5\%, yet subtracting the centroid shift jumps \texttt{Gemma-2-9B-it} to 32.2\% (16 wins vs.\ 2 losses, $p = 0.0013$) and lifts \texttt{Llama-3.1-8B-Instruct} to 22.0\%. Across all layers we checked, \texttt{prompt\_last} and \texttt{visual\_last} stay near chance (0.0\% to 3.4\%), so early visual patch averages carry the signal. Patching work inside single VLMs shows that models can use either direct visual paths or text-mediated paths depending on the task \citep{salazar2026pathways}. Our cross-family swap picks up that early visual-patch path.

One recipient did not transfer at all. \texttt{Qwen3-8B}, a reasoning-tuned model, worked well under self-swap (81.4\% Top-1@50), so the intervention hook itself functioned properly. External transfer from both donors, however, stayed at 1.7\% even on pure text prompts (validation cosine 0.33, versus 0.68 to 0.75 for \texttt{Gemma-2-9B-it} and \texttt{Llama-3.1-8B-Instruct}). Whether reasoning post-training generally disrupts linear cross-model alignment is an open question for follow-up work.

\section{Limitations and Conclusion}
\label{sec:conclusion}

Because this work is exploratory, there are some limitations. We only tested single-entity facts; testing with busy scenes or multi-step visual reasoning is suggested for a follow-up. The swap needs white-box access to hidden states in both models, and \texttt{Qwen3-8B} did not align even on text, so linear transfer does not hold for every post-training setup. For \texttt{Qwen3.5-9B} into \texttt{Llama-3.1-8B-Instruct}, we swept donor layers on the 59 test images so a follow-up should lock the donor layer on a separate validation split as we did for Gemma models. In order to narrow the confidence intervals, future tests should also use larger benchmarks like InfoSeek \citep{chen2023infoseek}. Finally, because our donors are VLMs rather than pure vision encoders, early visual patch vectors may already reflect partial internal verbalization; while transfer right after the vision projector (L3 with shift) and chance-level \texttt{prompt\_last} scores argue against pure final-token decoding, direct logit-lens checks on \texttt{visual\_mean} and pure vision encoders remain important controls for the full paper.

The main takeaway is that visual activations from a VLM can trigger factual recall inside a frozen text-only LLM from a different family. One rotation fit strictly on text lets \texttt{Gemma-2-9B-it} and \texttt{Llama-3.1-8B-Instruct} identify unseen flags and landmarks from \texttt{Qwen3.5-9B} well above shuffled controls, reaching 39.0\% Top-1@50 in \texttt{Gemma-2-9B-it} at the layer chosen on validation (L8) and 30.5\% in \texttt{Llama-3.1-8B-Instruct}. Subtracting one constant shift estimated on validation images helps most right after the vision projector (layer 3) and triples first-token exact match at layer 8. Out of the token positions we tested, the signal came from early visual patch averages rather than the final prompt token. Code, datasets, and experimental results are available at \url{https://github.com/ykro/platos-key-cross-modal}.

\section*{Acknowledgments and AI Use Disclosure}
AI coding and writing assistants were used to help implement experiment scripts, build validation tests, generate figure code, and polish English phrasing. All experimental design decisions, analyses, statistical checks, references, and claims were verified by the author, who takes full responsibility for the manuscript.

\setlength{\bibsep}{1.0pt plus 0.3pt}
\bibliographystyle{plainnat}
{\small\bibliography{references}}

\end{document}